\documentclass[letterpaper,10pt,conference]{ieeeconf}
\IEEEoverridecommandlockouts
\ifdefined\pdfminorversion
\fi
\usepackage{amsmath,amssymb,amsfonts}
\usepackage{graphicx,booktabs,multirow,array}
\usepackage{xcolor,cite}
\usepackage[expansion=false,nopatch=eqnum]{microtype}
\makeatletter
\let\NAT@parse\undefined
\makeatother
\usepackage[hidelinks]{hyperref}
\hypersetup{
  pdftitle={MonoCatch: Learning to Intercept and Secure Thrown Objects with a Dexterous Hand},
  pdfauthor={Xiyue Dong, Ke Zhang, Jie Tan, Lixin Xu, Jiaju Yin, Menghao Yin, Senming Tan, Renjing Xu},
  pdfsubject={Robotics preprint},
  pdfkeywords={Dexterous manipulation, reinforcement learning, visual tracking, sim-to-real transfer},
  pdflang={en}
}

\makeatletter
\renewcommand{\@maketitle}{%
  \begingroup\centering
  \vskip 4pt
  {\fontsize{17.5}{20}\selectfont\bfseries\@title\par}%
  \vskip 7pt
  {\fontsize{12}{15}\selectfont\@author\par}%
  \vskip 0pt% Include the affiliation descenders in the measured title height.
  \endgroup}
\makeatother
\newcommand{\aff}[1]{\textsuperscript{#1}}
\newcommand{\equalmark}{\textasteriskcentered}
\newcommand{\correspondingmark}{\textdagger}
\title{MonoCatch: Learning to Intercept and Secure\\
       Thrown Objects with a Dexterous Hand}
\author{%
  Xiyue Dong\aff{1,2,\equalmark}\qquad
  Ke Zhang\aff{1,2,\equalmark}\qquad
  Jie Tan\aff{2,\equalmark}\qquad
  Lixin Xu\aff{1,2}\\
  Jiaju Yin\aff{1,2}\qquad
  Menghao Yin\aff{1,2}\qquad
  Senming Tan\aff{2}\qquad
  Renjing Xu\aff{1,\correspondingmark}\\[3pt]
  {\normalsize
   \aff{1}\,The Hong Kong University of Science and Technology (Guangzhou)\qquad
   \aff{2}\,BrainCo}%
  \thanks{\smash{\aff{\equalmark}}\,Equal contribution.\qquad
          \smash{\aff{\correspondingmark}}\,Corresponding author.\qquad
          \href{https://richadoxy.github.io/monocatch/}{\textcolor[HTML]{354F70}{Project page}}}%
}

\begin{document}
\bstctlcite{monocatch:authorlimit}
\maketitle
\thispagestyle{empty}
\pagestyle{empty}

\begin{abstract}
At close range, a robot has little time to intercept a thrown object. Even if the palm arrives in time, a rigid object can rebound before the fingers close.
Using the first few frames from one fixed RGB camera, \textsc{MonoCatch} predicts where and when to intercept the object. Its intercept prediction module combines a learned depth prior with a gravity-based trajectory fit.
We train the arm and hand with multi-agent reinforcement learning. The palm moves with the object to cushion impact. The hand uses the current arm action to time finger closure. A toss into a basket tests whether the grasp holds through the swing.
Sparse ray tracing models occlusion in 25,000 parallel environments on one GPU. Trained on 40 objects, \textsc{MonoCatch} achieves a mean catch rate of 79.55\% on ten unseen objects. The catch rate falls to 62.52\% without intercept prediction, 73.40\% without the pre-contact cushioning reward, and 70.38\% without arm-action conditioning.
We calibrate joint dynamics, object-palm contact, and visual delay through real-to-sim system identification. Without further training, the real robot catches 88 of 120 throws across 12 objects and completes the catch and toss in 78 trials.

\end{abstract}

\section{Introduction}
\label{sec:intro}

\suppressfloats[t]
\begin{figure}[t]
\centering
\includegraphics[width=\columnwidth]{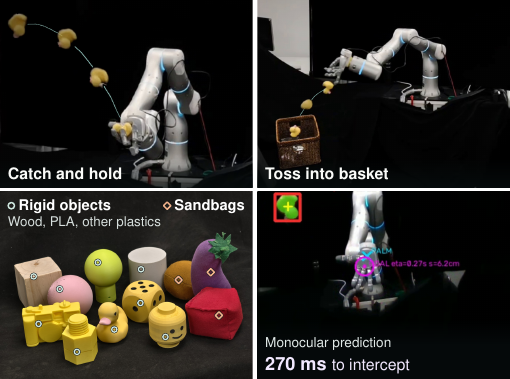}
\caption{\textbf{MonoCatch on the real robot.} The same hand catches a toy duck and tosses it into the basket (top). Circles mark the nine rigid objects and diamonds mark the three sandbags (bottom left). In the RGB view (bottom right), the predicted time to the catch plane is 270~ms.}
\label{fig:teaser}
\vspace{-4pt}
\end{figure}

When a thrown object first enters the camera's view in mid-flight, a robot may have to start moving its hand before it can estimate depth accurately. Even a well-timed interception can end in a rebound, especially when a rigid object strikes the palm. To test whether the hand secures the object, we ask the robot to toss it into a basket after the catch (Fig.~\ref{fig:teaser}).

A single fixed RGB camera can track an unmarked object through changes in image position and apparent size~\cite{kim2026pixel2catch}. This simplifies the sensing setup compared with stereo cameras or external motion capture~\cite{bauml2010kinematically,kim2014catching}. Robots have caught soft rubber balls~\cite{namiki2003catching} and sandbags~\cite{zhang2025catchit}, and prior work has studied how to soften the impact of a catch~\cite{salehian2016softly}. We ask how a robot can use a short monocular track to intercept objects of different shapes and materials and retain them through the next arm swing. This task poses four challenges.

\par\addvspace{3.5pt}\noindent\emph{1)~Interception from a short monocular track.}
The first few frames reveal motion across the image but give little indication of depth~\cite{ribnick2009estimating}. Waiting for a longer track can improve the prediction of where and when the object will arrive, but it also leaves the arm less time to reach that point.

\par\addvspace{3.5pt}\noindent\emph{2)~Grasp stability after impact.}
Moving the palm with the incoming object can soften the impact, but it also changes when the fingers must close. As the fingers wrap around the object, they can block the camera's view. Finger motion and the gap between commanded and measured joint positions then give indirect evidence of contact.

\par\addvspace{3.5pt}\noindent\emph{3)~Visual simulation at scale.}
Rendering a full image in every environment consumes substantial GPU memory. Projecting the object's center is cheaper, but it can report a detection even when the palm blocks the camera's view.

\par\addvspace{3.5pt}\noindent\emph{4)~Sim-to-real transfer of catching motions.}
A policy can succeed in simulation yet lose the object on hardware if the simulated hand closes too quickly or the simulated object rebounds too little. Both the robot's response and the contact dynamics matter.

\par\addvspace{2pt}
We introduce \textsc{MonoCatch}, a reinforcement learning framework that pairs a monocular intercept prediction module with separate arm and hand policies (Fig.~\ref{fig:overview}). We train the policies in simulation across a range of shapes, masses, and flight paths, then test them on a real robot. We make four contributions.
\begin{itemize}
    \item \textbf{Online prediction of where and when to intercept.}
    Our intercept prediction module combines a learned depth prior with a gravity-based trajectory fit to predict where and when to intercept a thrown object. The prior uses image motion and relative changes in apparent size to guide the fit during the first few \mbox{frames (Section~\ref{sec:method_perception})}.

    \item \textbf{Timing finger closure with palm motion.}
    We reward the arm for moving the palm with the object just before contact. The hand policy uses the current arm action to anticipate palm motion and time finger closure. We penalize rebounds and reward the robot for retaining the object through the swing (Section~\ref{sec:method_control}).

    \item \textbf{Memory-efficient simulation of visual observations.}
    We trace sparse rays over the object's projected region to model occlusion by the arm and fingers without rendering full images. This allows us to train in 25,000 parallel environments on a single GPU (Section~\mbox{\ref{sec:method_visual_sim}}).

    \item \textbf{Real-to-sim system identification for zero-shot transfer.}
    We fit arm and finger responses to joint recordings, calibrate contact from drop and tilt tests, and measure the camera and tracking delays. We train in this calibrated simulator and deploy the policies without further tuning (Section~\ref{sec:method_safety}).
\end{itemize}

\section{Related Work}
\label{sec:related}

\subsection{Robotic Catching with Monocular Vision}
\label{sec:related_catching}

Robots have used stereo vision or motion capture to estimate an object's flight path and plan an intercept~\cite{bauml2010kinematically,kim2014catching,lampariello2011trajectory}. Forrai et~al.~\cite{forrai2023event} use an event camera to guide a quadruped that catches balls in a net. Catch~It!~\cite{zhang2025catchit} uses an RGB-D camera to track thrown sandbags and coordinates a mobile base, arm, and hand to catch them.

Pixel2Catch~\cite{kim2026pixel2catch} is closest to our sensing setup. It tracks an object's bounding box with a single RGB camera. The arm and hand policies receive the box center, width, and height, along with their changes between frames. The robot must infer motion in depth from these image cues. We focus on close-range throws in which the object may first enter the camera's view in mid-flight. This leaves the robot only a few frames to guide the initial reach.

\subsection{Dexterous Catching and Throwing}
\label{sec:related_throwing}

Namiki et~al.~\cite{namiki2003catching} used a high-speed multifingered hand to catch a soft rubber ball. To soften the impact, Mirrazavi Salehian et~al.~\cite{salehian2016softly} control the velocity of the hand as it meets the object. Pixel2Catch~\cite{kim2026pixel2catch} evaluates both whether the robot reaches the object and whether the hand retains it after contact.

Throwing tasks differ in how the robot acquires the object. TossingBot~\cite{zeng2020tossingbot} learns where to grasp an object in a bin and how to throw it into a target box. In dynamic handover, one hand throws the object and the other catches it~\cite{huang2023dynamic}.

In our task, the same hand catches the incoming object and tosses it into a basket. This tests whether a grasp formed on impact holds as the arm accelerates into the swing.

\section{Methodology}
\label{sec:method}

\setlength{\dbltextfloatsep}{15pt plus 3pt minus 2pt}
\begin{figure*}[t]
\centering
\vspace{6bp}
\addtolength{\abovecaptionskip}{-3bp}
\includegraphics[width=\textwidth]{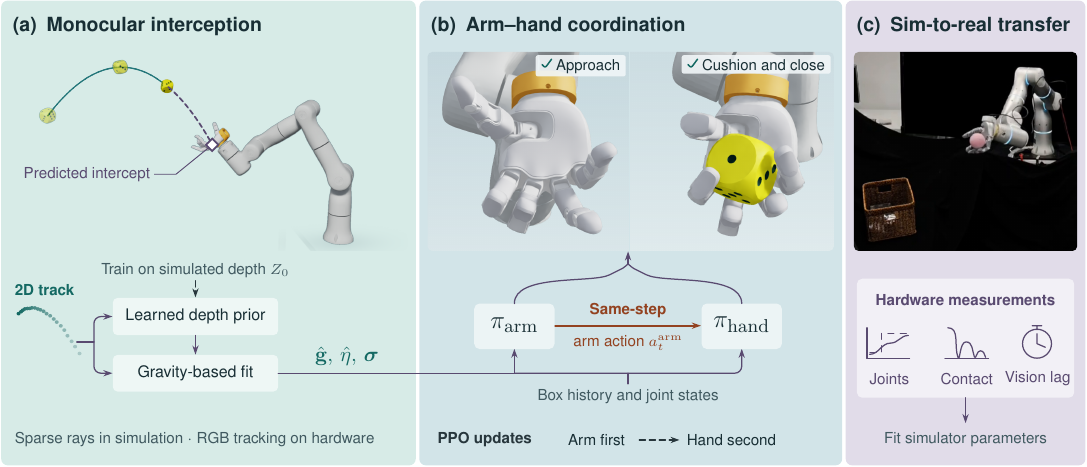}
\caption{\textbf{MonoCatch overview.}
(a)~We obtain a short 2D track from sparse rays in simulation or a single RGB camera on the robot. A learned depth prior guides a gravity-based fit to the observed flight path (solid curve). The dashed curve extends the fit to the predicted intercept (diamond). Both policies receive the target relative to the palm ($\hat{\mathbf g}$), the time to intercept ($\hat\eta$), and their uncertainties ($\boldsymbol\sigma$).
(b)~At each control step, the hand policy uses the current arm action to time finger closure. During training, we apply proximal policy optimization (PPO) updates to the arm policy first and the hand policy second.
(c)~We use hardware measurements to calibrate joint dynamics, hand--object contact, and visual delay in simulation. We deploy both policies on the real robot without further tuning.}
\label{fig:overview}
\vspace{\dimexpr-4pt-3bp\relax}
\end{figure*}

\noindent\textbf{System overview.}
From a short sequence of detections, \textsc{MonoCatch} estimates where and when the object will cross a horizontal plane within the arm's reach (Fig.~\ref{fig:overview}). Both policies receive this estimate and its uncertainty. At each control step, the arm selects an action and the hand uses that action to choose finger targets. After a stable catch, the same policies control the swing and release. We train in a simulator calibrated against hardware measurements and deploy the policies without further tuning.

\subsection{Monocular Interception}
\label{sec:method_perception}

\noindent\textbf{Depth from the first few frames.}
A detection gives a direction from the camera to the object. Early in flight, trajectories at different depths can produce nearly the same image motion. On hardware, we extract masks from rectified RGB frames with Cutie~\cite{cheng2024cutie}. Each mask's centroid gives an image position, and the square root of its pixel area gives an apparent size $s_k$ at time $t_k$. When only a box is available, we use its center and $s_k=\sqrt{w_k h_k}$. The fit excludes detections clipped by the image boundary.

An ensemble of recurrent networks trained on simulated flights estimates the object's depth along the optical axis at the first accepted detection. The inputs are image position, image velocity, elapsed time, and relative size $\log(s_k/s_0)$. The ratio cancels a constant scale error in apparent size. The ensemble returns a depth estimate $\mu_Z$ and a standard deviation $\sigma_Z$ that reflects both prediction uncertainty and disagreement among the networks.

\noindent\textbf{Updating the flight prediction.}
Let $\boldsymbol\theta=(\mathbf p_0,\mathbf v_0)$ denote the initial position and velocity in camera coordinates. We combine a gravity-based fit to the image track~\cite{ribnick2009estimating} with the learned depth prior as follows.
\begin{equation}
\hat{\boldsymbol\theta}=\arg\min_{\boldsymbol\theta}
\left[\mathcal L_{\rm reproj}+\mathcal R_{\rm init}
+w_Z(T)\,\mathcal L_{\rm depth}\right].
\label{eq:map_obj}
\end{equation}
The reprojection term $\mathcal L_{\rm reproj}$ applies a Huber loss to the difference between predicted and observed pixel coordinates normalized by the image noise scale $\sigma_{\rm px}$. A broad Gaussian prior $\mathcal R_{\rm init}$ on the initial state stabilizes the fit for short tracks. The depth term $\mathcal L_{\rm depth}$ penalizes the squared difference between the fitted initial depth and $\mu_Z$. Its weight is
\begin{equation}
w_Z(T)=\frac{\gamma}{\sigma_Z^2}\exp\!\left[-\left(\frac{T}{\tau_a}\right)^2\right],
\label{eq:anneal}
\end{equation}
where $T$ is the observed track duration and $\tau_a$ sets the decay timescale. We gradually increase $\gamma$ during training as the depth estimator learns. Within each flight, the prior guides early predictions and loses influence as the track grows. Less certain depth estimates carry less weight. We update the fit with Gauss--Newton iterations as new detections arrive.

In world coordinates, we find where and when the fitted trajectory crosses the catch plane on descent. We propagate uncertainty in the fit to the crossing position and time, inflating it for large reprojection errors. We shift uncertain targets toward the center of the reachable region. Both policies receive the target $\hat{\mathbf g}$ relative to the palm, the remaining time $\hat\eta$, and the standard deviations $\boldsymbol\sigma=(\sigma_x,\sigma_y,\sigma_\eta)$ of the horizontal coordinates and time.

\subsection{Coordinating the Arm and Hand for a Secure Catch}
\label{sec:method_control}

\noindent\textbf{Conditioning finger commands on the arm action.}
At step $t$, the hand uses the current arm action to choose finger targets (Fig.~\ref{fig:overview}(b)). Given arm and hand observations $o_t^{\mathrm{arm}}$ and $o_t^{\mathrm{hand}}$, we sample the actions in this order during training.
\begin{equation}
\begin{aligned}
a_t^{\mathrm{arm}} &\sim \pi_{\mathrm{arm}}(\cdot \mid o_t^{\mathrm{arm}}),\\
a_t^{\mathrm{hand}} &\sim \pi_{\mathrm{hand}}(\cdot \mid o_t^{\mathrm{hand}}, a_t^{\mathrm{arm}}).
\end{aligned}
\label{eq:action_conditioning}
\end{equation}
In simulation and on hardware, the hand receives the arm action before the resulting motion appears in the joint measurements. During interception, the controller scales the arm's proposal, adds it to the inverse-kinematics reference for the intercept, and applies joint limits.

Both policies observe a short history of object bounding boxes, basket geometry, the palm pose from forward kinematics, and the intercept estimate. Each also receives its own joint positions and velocities, current joint targets, and previous commands.

\noindent\textbf{From interception to a stable grasp.}
We first reward the arm for moving the palm toward the predicted intercept. As contact becomes imminent, a \emph{pre-contact cushioning reward} replaces the approach reward. It encourages the palm to move with the object to soften the impact and give the fingers time to close. Both policies earn rewards for low relative speed at contact and for retaining the object. A rebound incurs a penalty (Fig.~\ref{fig:reward-design}).

When the fingers obscure the object, finger speed and the difference between commanded and measured flexion give indirect evidence of resistance to closure. During the toss, the arm policy commands joint motion directly. We use the palm position and velocity from forward kinematics to predict where the object would cross the basket plane if released at the current step. Both policies receive this estimate to guide release timing. The reward favors entry near the basket center at a moderate downward speed to reduce bounce-out.

\setlength{\textfloatsep}{12pt plus 2pt minus 2pt}
\setlength{\abovecaptionskip}{4pt}
\noindent\textbf{Policy training.}
We train both policies with multi-agent proximal policy optimization (MAPPO)~\cite{yu2022surprising} and sequential updates adapted from heterogeneous-agent PPO (HAPPO)~\cite{kuba2022trust}. We update the arm policy first. We account for the change in the arm's action distribution when updating the hand. During training, the critics use privileged information about object motion and contact forces~\cite{pinto2018asymmetric}. At deployment, the policies use visual observations and robot state, and the hand also receives the current arm action.

\suppressfloats[t]
\begin{figure}[t]
\centering
\vspace{6bp}
\addtolength{\abovecaptionskip}{-2bp}
\includegraphics[width=\columnwidth]{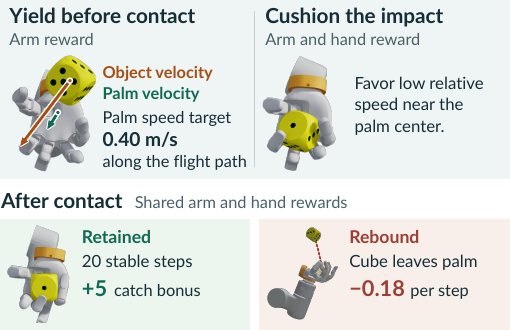}
\caption{\textbf{Catch rewards in the final stage of training.} Only the arm earns the pre-contact cushioning reward (top left). Both policies earn a reward for low relative speed near the palm center at contact (top right), a bonus for sustained contact (bottom left), and a penalty for each step with a rebound (bottom right).}
\label{fig:reward-design}
\vspace{-4bp}
\end{figure}

\subsection{Simulating Visual Observations at Scale}
\label{sec:method_visual_sim}

GPU simulators support thousands of parallel environments~\cite{makoviychuk2021isaac,mittal2025isaaclab}. In Isaac Lab, we use NVIDIA Warp to sample a sparse grid of rays over the image region bounded by the object's projected sphere. Each ray tests the object against static scene depth and the moving arm and finger meshes. Visible hits define the bounding box. A fully occluded object yields no detection. The GPU queries each mesh in its local frame, sharing one acceleration structure per mesh across all environments.

\begin{figure}[!ht]
\centering
\includegraphics[width=\columnwidth]{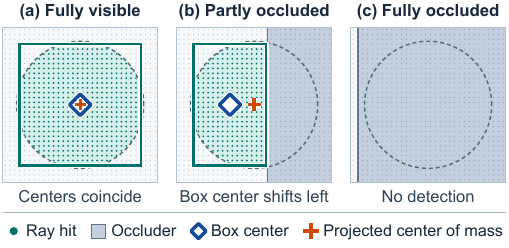}
\caption{\textbf{Occlusion in simulation.} The ball stays fixed as the occluder moves left. The box encloses visible ray hits. The cross marks the projected center of mass before pixel noise is added.}
\label{fig:occlusion}
\end{figure}

\setlength{\dbltextfloatsep}{12pt plus 2pt minus 2pt}
\setlength{\dblfloatsep}{10pt plus 1pt minus 1pt}
\setlength{\intextsep}{9pt plus 2pt minus 1pt}
The policies receive boxes at the control rate. To provide more frequent observations to the intercept predictor, we project the simulated center of mass at physics substeps and add pixel noise. Ray tests determine when the object is visible (Fig.~\ref{fig:occlusion}). We scale apparent size inversely with depth and perturb it to model mask bias and rotation. We also simulate missed detections and tracking delays.

\subsection{Calibrating the Simulator for Transfer to the Real Robot}
\label{sec:method_safety}

Prior work has transferred vision-based manipulation policies from simulation to real hands~\cite{handa2023dextreme,chen2023visual}. We calibrate actuator dynamics and latency~\cite{tan2018sim,hwangbo2019learning} against hardware measurements and also measure rebound and slip on the palm (Fig.~\ref{fig:overview}(c)).

\noindent\textbf{Arm and finger response.}
We compare recorded and simulated joint trajectories under the same commands to identify the model parameters~\cite{chebotar2019closing}. For the arm, we fit command delay, velocity smoothing, and braking in the joint-position controller. For the fingers, we fit joint delays, stiffness, damping, and friction with the arm in motion. We use the cross-entropy method to test candidate parameters in parallel, then check the fitted responses on held-out motions.

\noindent\textbf{Rebound and slip.}
We drop the polylactic acid (PLA) dice onto a level palm and measure the release and rebound heights above the palm. We estimate restitution as $e=\sqrt{h_{\rm rebound}/h_{\rm drop}}$. We then tilt the wrist slowly and record the angle $\theta_{\rm slip}$ at the onset of sliding. The static friction coefficient of the dice is $\mu_s=\tan\theta_{\rm slip}$. We repeat both tests with the simulated hand and adjust its contact parameters to reproduce the observed bounce and slip. These measurements set the reference for varying contact properties during training.

\noindent\textbf{Vision delay.}
We compare the arm's motion in the image with its motion projected from encoder readings. The time shift that best aligns the two traces estimates the camera lag. We add the measured tracking time and apply the resulting delay to simulated observations (Section~\ref{sec:real_sysid}).

\noindent\textbf{Executing the learned commands.}
Safety filters can constrain actions during both training and deployment~\cite{wabersich2023data,cheng2019end}. We use the same torque limits in both settings. The controller predicts joint torques using simulator dynamics during training and Pinocchio~\cite{carpentier2019pinocchio} on hardware. To stay within a preset fraction of each joint's rated torque, it scales the accelerations of the proximal joints first and then, if needed, those of the entire arm. The policy observes the adjusted command at the next step.

\section{Experiments}
\label{sec:exp}

The palm can reach a thrown object in time and still lose it on impact. We test how intercept prediction, palm motion before contact, and the hand's access to the arm action affect the catch and the subsequent toss.

\begin{table*}[!t]
\centering
\vspace{6bp}
\AddToHookNext{env/center/begin}{\addtolength{\baselineskip}{-2bp}}
\addtolength{\abovecaptionskip}{-4bp}
\caption{Contact, catch, and catch-and-toss rates in simulation (\%)}
\label{tab:main_ablations}
\small
\setlength{\tabcolsep}{2pt}
\renewcommand{\arraystretch}{1.04}
\begin{tabular*}{\textwidth}{@{\extracolsep{\fill}}lccccc@{}}
\toprule
\multirow{2}{*}{Policy} & \multicolumn{2}{c}{Seen objects (40)} & \multicolumn{3}{c}{Unseen objects (10)} \\
\cmidrule(lr){2-3}\cmidrule(l){4-6}
& Catch & Catch + toss & Contact & Catch & Catch + toss \\
\midrule
Pixel2Catch-style & $56.05\pm0.67$ & $44.34\pm0.84$ & $99.27\pm0.13$ & $57.26\pm0.54$ & $44.05\pm0.70$ \\
Catch It!-style (3D) & $45.73\pm0.81$ & $14.91\pm0.41$ & $98.35\pm0.14$ & $46.38\pm1.42$ & $15.91\pm0.65$ \\
\midrule
\textsc{MonoCatch} w/o intercept prediction & $59.94\pm1.22$ & $52.57\pm1.38$ & $99.75\pm0.13$ & $62.52\pm1.08$ & $54.45\pm0.84$ \\
\textsc{MonoCatch} w/o pre-contact cushioning reward & $72.44\pm0.53$ & $57.45\pm1.11$ & $99.92\pm0.07$ & $73.40\pm0.69$ & $58.88\pm0.58$ \\
\textsc{MonoCatch} w/o arm-action conditioning & $69.06\pm0.69$ & $46.66\pm1.19$ & $99.89\pm0.04$ & $70.38\pm0.44$ & $46.60\pm1.02$ \\
\midrule
\textbf{\textsc{MonoCatch}} & {\boldmath$79.10\pm1.48$} & {\boldmath$67.07\pm1.52$} & {\boldmath$99.92\pm0.03$} & {\boldmath$79.55\pm0.57$} & {\boldmath$66.42\pm0.83$} \\
\bottomrule
\end{tabular*}\par
\smallskip
\begin{minipage}{\textwidth}
\footnotesize We report the mean $\pm$ sample standard deviation over five seeds, weighting objects equally within each seed. ``Catch + toss'' is the fraction of all completed trials in which the robot caught the object and tossed it into the basket. The cushioning ablation removes only ``Yield before contact'' (Fig.~\ref{fig:reward-design}).
\end{minipage}
\end{table*}

\suppressfloats[t]
\begin{figure}[t]
\centering
\includegraphics[width=\columnwidth]{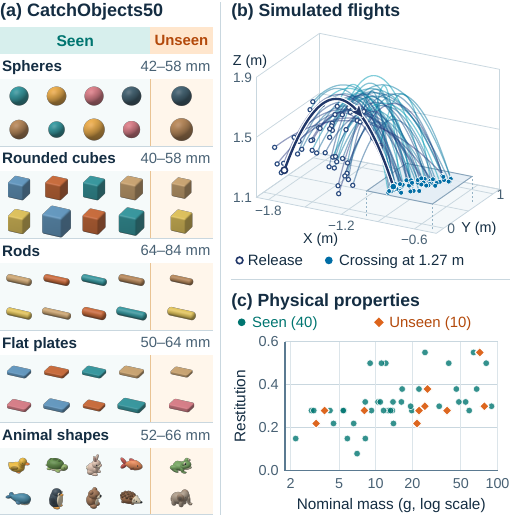}
\caption{\textbf{CatchObjects50.} (a)~Shape families and ranges of maximum extent (longest side of the bounding box). (b)~One randomly sampled throw per object, projected under gravity from its recorded release state to the catch plane. (c)~Nominal masses and coefficients of restitution.}
\label{fig:object_split}
\end{figure}

\subsection{Catching and Tossing Different Objects}
\label{sec:exp_setup}

\textsc{CatchObjects50} (Fig.~\ref{fig:object_split}) includes ten spheres, ten rounded cubes, ten rods, ten flat plates, and ten animal shapes. They vary in size, mass, friction, and restitution. We train on eight objects per family (40 seen) and reserve two for evaluation (10 unseen).

The 7-DOF arm and 21-DOF hand act at 30\,Hz in a 120\,Hz simulator. \textsc{MonoCatch} receives boxes at 30\,Hz and centroids at up to 60\,Hz. We train each policy from scratch for 100,000 control steps in 25,000 parallel environments. For each of five seeds (2026--2030), we run the final policies without exploration for 600 control steps in 400 parallel environments for seen objects and 500 for unseen objects.

\noindent\textit{What counts as success?}
We record \emph{contact} when the hand touches the object in flight. A \emph{catch} requires 20 consecutive control steps of hand contact without support from the table or basket. Throughout this interval, the object must stay within 8\,cm of the palm at a relative speed below 0.30\,m/s.

For \emph{catch and toss}, the robot must release the caught object outside the basket opening. The object must fly for at least 0.12\,s, travel at least 25\,cm horizontally, and enter the basket from above. Any further contact with the robot or table invalidates the toss. During training, a toss counts once the object has rested in the basket for 0.5\,s. In evaluation, the object must still be inside 2\,s after entry.

\noindent\textit{Baselines.}
We adapt two catching methods to our fixed-base robot and add the basket toss to both. Our Pixel2Catch-style policy~\cite{kim2026pixel2catch} learns arm and hand actions in parallel from 2D box tracks and robot state, without an explicit intercept target. Our Catch It!-style policy~\cite{zhang2025catchit} first learns to track the object with the hand open, then trains the arm and fingers together. It receives noisy 3D object positions and velocities from the simulator even during occlusion. Neither baseline gives the hand the current arm action. We also train three variants of \textsc{MonoCatch}, each with one component removed (Table~\ref{tab:main_ablations}).

\begin{figure}[!t]
\centering
\includegraphics[width=\columnwidth]{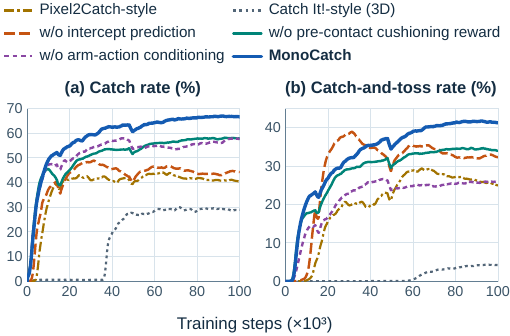}
\caption{\textbf{Learning to catch and toss.} Each curve shows a training run on the seen objects. We estimate catch and catch-and-toss rates from episodes completed in a sliding window of 1,600 control steps.}
\label{fig:training_curves}
\end{figure}

By the end of training, \textsc{MonoCatch} had the highest catch and catch-and-toss rates among the six policies (Fig.~\ref{fig:training_curves}).

On unseen objects, all six policies had mean contact rates above 98\%, yet catch rates ranged from 46.38\% to 79.55\%. \textsc{MonoCatch} outperformed the stronger baseline, Pixel2Catch-style, by 22.29 percentage points in catch rate and 22.37 points in catch-and-toss rate. Its catch rate was similar for seen objects (79.10\%, 8,926 trials) and unseen objects (79.55\%, 11,165 trials).

\subsection{Predicting the Intercept from a Short Track}
\label{sec:exp_perception}

To remove intercept prediction, we disabled both the learned depth prior and the gravity-based trajectory fit (Section~\mbox{\ref{sec:method_perception}}) and retrained the policy from scratch. Both actors still saw the last four boxes at 30\,Hz, and the hand received the current arm action. The arm commanded joint increments directly, without an inverse-kinematics reference. Neither actor saw the simulator's target for the approach and cushioning rewards.

The contact rate was 99.75\% on unseen objects. The catch rate fell from 79.55\% to 62.52\% (a 17.03-point drop). The~catch-and-toss rate fell from 66.42\% to 54.45\%. Both rates fell on all ten objects. This comparison tests the prediction module together with the arm reference it supplies.

\begin{figure}[!t]
\centering
\includegraphics[width=\columnwidth]{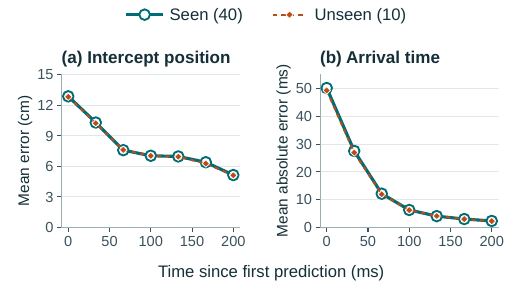}\par\smallskip
\includegraphics[width=\columnwidth]{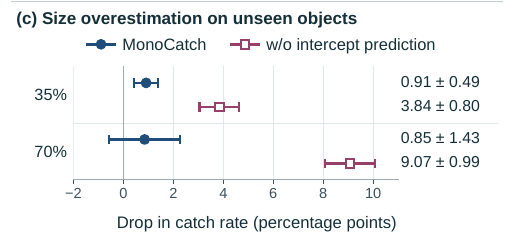}
\caption{\textbf{Intercept errors and sensitivity to size bias.} (a)~Horizontal position error and (b)~absolute timing error at the catch plane in 20,091 simulated throws. Time starts at the first valid prediction. (c)~Drop in catch rate on ten unseen objects relative to the original scale, paired by policy and seed. Markers show means across five seeds with equal weight per object. Shading and error bars show $\pm$ one sample standard deviation.}
\label{fig:localization_analysis}
\end{figure}

\smallskip
\noindent\textit{How soon can the robot predict the intercept?}
For each trial of the full policy in Table~\ref{tab:main_ablations}, we used the release position, velocity, and gravity to compute where and when the object's center of mass would cross the 1.27\,m catch plane on descent. Fig.~\ref{fig:object_split}(b) shows one such path for each object. Using the free-flight path gives a reference even when the hand touches the object before it reaches the plane. We measured position and timing errors against this reference (Fig.~\mbox{\ref{fig:localization_analysis}(a)--(b)}).

\begin{figure*}[!t]
\centering
\vspace{6bp}
\addtolength{\abovecaptionskip}{-3bp}
\includegraphics[width=.423\textwidth]{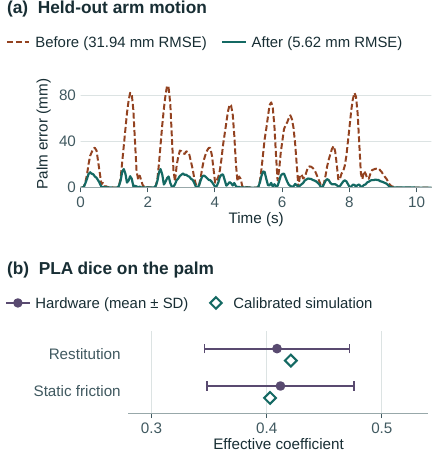}\hfill
\includegraphics[width=.552\textwidth]{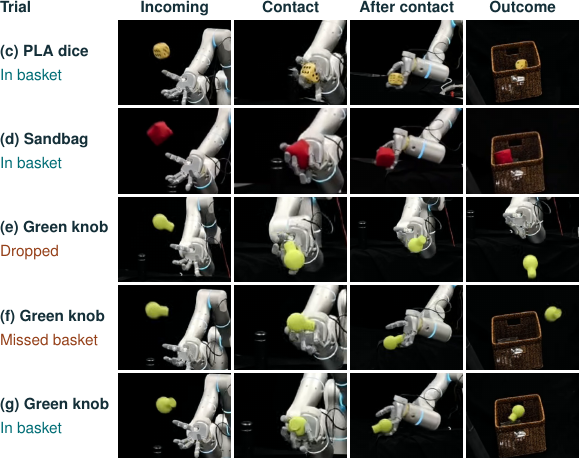}
\caption{\textbf{Simulator calibration and real-robot trials.} (a)~Simulated palm position error relative to encoder-based estimates on a held-out motion. (b)~Restitution from four drops and static friction from five tilt tests (hardware mean $\pm$ SD). The dice (c) and red sandbag (d) land in the basket. Three trials with the green knob show a drop before the swing (e), a catch followed by a missed basket (f), and a successful catch and toss (g).}
\label{fig:sysid}
\vspace{-3bp}
\end{figure*}

The first valid prediction required at least two detections and came a median of 67\,ms after release in both sets. In the next 100\,ms, mean errors on unseen objects fell from 12.82 to 7.04\,cm and from 49.31 to 6.25\,ms, leaving a median of 378\,ms before crossing. By 200\,ms after the first prediction, the errors were 5.12\,cm and 2.29\,ms. All seven measurements preceded contact on every throw.

At each step, mean errors differed by less than 0.13\,cm and 0.9\,ms between sets. We used noisy simulated centroids for both sets (Section~\mbox{\ref{sec:method_visual_sim}}). Tracking errors on real objects may vary more with shape and occlusion.

\smallskip
\noindent\textit{What if the tracker overestimates object size?}
The full policy and the variant without intercept prediction both receive box dimensions. A constant scale factor cancels in the depth prior's size ratio $s_k/s_0$. We increased box widths, heights, and the predictor's size measurements by 35\% or 70\% throughout each throw, keeping detection centers fixed. For each policy and seed, we measured the drop in catch rate relative to a new run at the original scale.

\smallskip
Both policies maintained mean contact rates above 99\%. With size overestimated by 35\% and 70\%, the mean catch rate of \mbox{\textsc{MonoCatch}} fell by 0.91 and 0.85 percentage points, respectively. Without intercept prediction, the drop grew from 3.84 to 9.07 points (Fig.~\ref{fig:localization_analysis}(c)). A bias that varies during flight can still distort the size ratio.

\subsection{From Hand Contact to a Secure Grasp}
\label{sec:exp_control}

\noindent\textit{Does moving the palm with the object help?}
We removed only the arm's pre-contact cushioning reward (Fig.~\ref{fig:reward-design}). The approach reward still switched off under the same conditions. We kept the rewards for low relative speed at contact and for retaining the object, along with the rebound penalty.

Both policies had a mean contact rate of 99.92\% on unseen objects (Table~\ref{tab:main_ablations}). Removing the reward lowered the catch rate by 6.15 percentage points and the catch-and-toss rate by 7.54 points. Both rates fell on the same nine objects. The catch rate fell most on the cork rod, from 70.65\% to 49.85\%.

In separate runs with the same ten objects and five seeds, we measured velocities one physics step (8.3\,ms) before the hand first touched the object. Without the reward, mean palm speed along the object's path fell from 0.20 to 0.13\,m/s. Mean relative speed between palm and object rose from 3.17 to 3.25\,m/s. Both changes held across all five seeds.

\smallskip
\noindent\textit{Does the hand benefit from the arm action?}
We set the hand policy's seven arm-action inputs to zero during training and evaluation. The hand still observed the palm pose and the predicted intercept. We kept the same rewards and policy update order.

On unseen objects, hiding the arm action reduced the catch rate by 9.17 percentage points and the catch-and-toss rate by 19.82 points. The full policy had a higher catch rate on nine of the ten objects. The largest gains were on the two rods, about 21 percentage points each.

For each object and seed, we also measured the fraction of catches that led to a successful toss. This fraction averaged 82.08\% with the arm action and 60.86\% without it. The hand also receives this input during the swing, so the difference can reflect grasp retention, release timing, or aim.

\subsection{Simulating Visual Observations at Scale}
\label{sec:exp_visual_scaling}

We measured aggregate throughput over 60 control steps with sparse rays alone and 30 in validation (Table~\ref{tab:visual_scaling}(a)). The $313\times$ ratio reflects both the larger number of parallel environments and extra work in validation, including full-frame rendering, repeated ray queries, and CPU mask processing.

To keep neighboring scenes out of view, we compared detections in one isolated environment (Table~\ref{tab:visual_scaling}(b)). In 45 of the 49 frames where rendering produced no detection, sparse rays also returned none. In the 448 frames where both detected the dice, the median distance between box centers was 0.50\,px and the mean intersection over union (IoU) was 0.956 (Table~\ref{tab:visual_scaling}(c)).

\setlength{\intextsep}{14pt plus 2pt minus 1pt}
\begin{table}[!ht]
\centering
\caption{Single-GPU throughput and detection agreement}
\label{tab:visual_scaling}
\small
\setlength{\tabcolsep}{3pt}
\renewcommand{\arraystretch}{1.16}
\begin{tabular*}{\columnwidth}{@{\extracolsep{\fill}}lcc@{}}
\toprule
\multicolumn{3}{@{}l}{\textit{(a) Largest runs tested on one RTX~5090 ($848\times480$)}} \\
Metric & Full frames + rays & Sparse rays only \\
\midrule
Environments & 128 & \textbf{25,000} \\
Env. steps/s & 297 & \textbf{92,929 (\boldmath$313\times$)} \\
GPU memory (GB) & 27.7 & \textbf{20.9} \\
\midrule
\end{tabular*}\par
\smallskip
\begin{tabular*}{\columnwidth}{@{\extracolsep{\fill}}lr@{}}
\multicolumn{2}{@{}l}{\textit{(b) Detection agreement in one isolated environment}} \\
\midrule
Visibility agreement & 493/498 (99.0\%) \\
Both detected the dice & 448 frames \\
Neither detected the dice & 45 frames \\
Sparse rays only & 4 frames \\
Full-frame rendering only & 1 frame \\
\midrule
\multicolumn{2}{@{}l}{\textit{(c) Box agreement when both detected the dice ($n=448$)}}\\
\midrule
Box-center distance (median) & 0.50\,px \\
Box-center distance (95th percentile) & 1.00\,px \\
Mean box IoU & 0.956 \\
\bottomrule
\end{tabular*}
\end{table}

\begin{table}[!t]
\centering
\caption{Real-robot results (counts for 10 throws per object)}
\label{tab:hardware}
\small
\setlength{\tabcolsep}{3pt}
\renewcommand{\arraystretch}{1.18}
\begin{tabular*}{\columnwidth}{@{\extracolsep{\fill}}lccc@{}}
\toprule
Object & Throws & Catch & Catch + toss \\
\midrule
PLA dice & 10 & 8 & 7 \\
Wooden block & 10 & 8 & 6 \\
Yellow block & 10 & 7 & 7 \\
Gray cylinder & 10 & 7 & 5 \\
Nut and bolt & 10 & 7 & 6 \\
Toy figure head & 10 & 7 & 6 \\
Toy duck & 10 & 6 & 5 \\
Pink ball & 10 & 6 & 5 \\
Green knob & 10 & 6 & 5 \\
\midrule
Red sandbag & 10 & 9 & 9 \\
Brown sandbag & 10 & 8 & 8 \\
Eggplant sandbag & 10 & 9 & 9 \\
\midrule
\textbf{All objects} & \textbf{120} & \textbf{88} & \textbf{78} \\
\bottomrule
\end{tabular*}
\end{table}

\subsection{Catching and Tossing on the Real Robot}
\label{sec:real_sysid}

We deployed the simulation-trained policy on a Flexiv Rizon~4 arm and a BrainCo Revo~3 hand without further tuning. We tested nine rigid objects and three sandbags (Fig.~\ref{fig:teaser}). Each object was thrown by hand ten times. The policy received visual input only from the fixed RGB camera. A second camera recorded the external views shown in Fig.~\ref{fig:sysid}(c)--(g). In the trials shown, we tracked all the objects with Cutie.

\smallskip
\noindent\textit{How closely did the simulator match the robot?}
On a held-out arm motion, calibration reduced the root-mean-square error in palm position relative to the joint encoder measurements from 31.94 to 5.62\,mm (Fig.~\ref{fig:sysid}(a)). For the 58\,mm PLA dice, the coefficients of restitution and static friction were 0.409 and 0.412 on the real palm and 0.421 and 0.403 in simulation (Fig.~\ref{fig:sysid}(b)). The hand response lag was 50.4\,ms. In a separate 30\,Hz test, image capture and tracking took 22.0 and 14.5\,ms, respectively. Their sum, 36.5\,ms, was close to one control~step.

\smallskip
\noindent\textit{Catch and toss outcomes.}
On the real robot, we counted a \emph{catch} if the hand held the object until the arm began its swing. For a \mbox{\emph{catch and toss}}, the robot also had to release the object during the swing, and the object had to land in the basket and stay there.

\textsc{MonoCatch} caught 88 of 120 throws and completed the catch and toss in 78 trials (Table~\ref{tab:hardware}). For rigid objects, the robot caught 62 of 90 throws and completed the toss in 52 of those 62 catches. For sandbags, it caught 26 of 30 throws and landed all 26 tosses in the basket.

In Fig.~\ref{fig:sysid}(c)--(d), the hand holds the PLA dice and the red sandbag through the swing and releases each object into the~basket.

The robot caught the green knob six times and landed five tosses. Fig.~\ref{fig:sysid}(e)--(g) shows three trials with the knob. In (e), it slipped from the fingers before the arm began to swing. In (f) and (g), the hand held the knob until release. The toss in (f) missed the basket, and the toss in (g) landed inside.

\section{Conclusion and Limitations}
\label{sec:conclusion}

With one fixed RGB camera, \textsc{MonoCatch} predicts where and when to intercept a thrown object. The palm moves with the object to cushion impact, and the hand uses the current arm action to time finger closure.

On ten unseen objects in simulation, the full policy and all three ablations achieved mean contact rates above 99\% (Table~\ref{tab:main_ablations}). Removing intercept prediction led to the largest drop in catch rate (17.03 percentage points). Without the pre-contact cushioning reward, relative speed rose before contact and the catch rate fell by 6.15 points. Withholding the arm action reduced the catch rate by 9.17 points and the catch-and-toss rate by 19.82 points.

We trained both policies in 25,000 parallel environments on one GPU using sparse ray tracing and a calibrated simulator. Without further training, the real robot caught 88 of 120 throws and completed the catch and toss in 78 trials.

Training throws came from a limited region in front of the robot. We plan to vary release positions around the robot and test whether it can catch objects arriving from new directions.

\IEEEtriggeratref{13}
\bibliographystyle{IEEEtran}
\bibliography{references}
\end{document}